\pdfoutput=1
\documentclass[sigconf]{acmart}

\copyrightyear{2026}
\acmYear{2026}
\setcopyright{cc}
\setcctype{by}
\acmConference[CIKM '26]{Proceedings of the 35th ACM International Conference on Information and Knowledge Management}{November 07--11, 2026}{Rome, Italy}
\acmBooktitle{Proceedings of the 35th ACM International Conference on Information and Knowledge Management (CIKM '26), November 07--11, 2026, Rome, Italy}
\acmDOI{10.1145/3799682.3840259}
\acmISBN{979-8-4007-2539-5/2026/11}

\usepackage{booktabs}
\usepackage{graphicx}
\usepackage{hyperref}
\usepackage{tikz}
\usetikzlibrary{positioning, arrows.meta, shapes.geometric}
\usepackage{balance}
\graphicspath{{figures/}}

\title{Real-Time Adaptive Tour Recommendation with Agentic AI}

\author{Kwan Hui Lim}
\orcid{0000-0002-4569-0901}
\affiliation{%
  \institution{Singapore University of Social Sciences}
  \department{School of Business}
  \city{Singapore}
  \country{Singapore}
}
\email{khlim@suss.edu.sg}

\author{Aldy Gunawan}
\orcid{0000-0003-0697-8619}
\affiliation{%
  \institution{Singapore Management University}
  \department{School of Computing and Information Systems}
  \city{Singapore}
  \country{Singapore}
}
\email{aldygunawan@smu.edu.sg}

\author{Carmen Kar Hang Lee}
\orcid{0000-0001-8878-939X}
\affiliation{%
  \institution{Singapore University of Social Sciences}
  \department{School of Business}
  \city{Singapore}
  \country{Singapore}
}
\email{carmenleekh@suss.edu.sg}

\begin{document}

\begin{abstract}
Tour-recommendation systems, including the recent wave of LLM-based travel planners, typically stop at plan generation: given a user request, they produce a single itinerary and stop.
Once the trip starts, however, tourists are left to handle disruptions such as rain, growing queues, transit breakdowns, or user fatigue.
We present AdaptTour, an agentic system that continues replanning after departure; its contribution is the overall control architecture.
Mid-trip signals (weather, queue length, transit disruption, user fatigue, and free-text feedback) are fused into a single context snapshot, typed triggers pass through a debounced registry, and a replanner locks the executed prefix and re-optimises the tail, re-enforcing every constraint at each pass: money budget, accessibility, per-member vetoes and boosts, and carbon preference.
The LLM is used only to score candidates, with a deterministic fallback for omitted candidates, and to generate the rationale presented to the traveller; selection, sequencing, routing, and constraint checking remain deterministic.
Weather is live, while crowd, transit, and fatigue are simulated for the demonstration and explicitly labelled as such in the interface.
The system provides a curated five-city catalogue of POIs (Singapore, Melbourne, London, New York, Paris), per-city fare tables, five travel modes, and OSRM-routed map polylines cached on disk for offline-capable visualisation.
Source code, tests, and JSONL scenario traces are publicly available to support reproduction.
\end{abstract}

\ccsdesc[500]{Computing methodologies~Intelligent agents}
\ccsdesc[300]{Computing methodologies~Planning and scheduling}
\ccsdesc[500]{Information systems~Recommender systems}
\ccsdesc[100]{Computing methodologies~Natural language processing}

\keywords{tour recommendation, agentic AI, large language models, real-time replanning, multi-signal fusion, system demonstration}

\maketitle

\section{Introduction}
\label{sec:introduction}

Tour and trip recommendation has been studied for over two decades as a constrained sequence optimization problem, with applications spanning urban tourism, lifelong learning excursions, and crisis response~\cite{Vansteenwegen2011EJOR, Lim2018KAIS, Gavalas2014JNCA, Halder2024AppliedSoftComputing}.
Recent years have seen a rapid shift towards travel planners built on large language models (LLMs), with systems such as ItiNera~\cite{Tang2024EMNLP}, TravelAgent~\cite{Chen2024TravelAgent}, and DeepTravel~\cite{Ning2025DeepTravel} generating full itineraries directly from natural-language user requests, while the TravelPlanner benchmark~\cite{Xie2024ICML} reports that even GPT-4 succeeds on under 1\% of queries.
While these systems have improved the quality of initial plans, they share a common limitation: once the itinerary is generated, the agent stops.
Mid-trip disruptions such as rain, long queues, transit breakdowns, or user fatigue are not handled by the system, while TravelPlanner~\cite{Xie2024ICML}, as a dominant benchmark, evaluates systems based on initial-plan quality alone.

Beyond this missing trip-time loop, our review of recent travel demos and benchmarks~\cite{Karmakar2025TripTide, Chen2024TravelAgent, Ning2025DeepTravel, Chaudhuri2025TripCraft, Singh2024EMNLPIndustry, Mayr2025RecSoGood, Banerjee2025ITT, Choi2025arXivATLAS} identified six capabilities that no single recent system provides jointly: money budgets at the optimiser, accessibility as a pre-retrieval filter, per-visit structured reasoning, mid-trip per-member vetoes and boosts, sandboxed booking with an audit log, and per-leg CO\textsubscript{2}e accounting.

\textbf{Contributions.}
We present AdaptTour, an agentic system for real-time adaptive tour recommendation whose contribution is an agentic control architecture rather than a set of new features:
(i) a closed mid-trip loop in which typed triggers (weather onset, crowd spike, transit disruption, fatigue, free-text feedback) pass through a debounced registry to a replanner that locks the executed prefix and re-optimises the tail, re-enforcing every constraint on each pass rather than applying it only at plan generation;
(ii) a division of labour that keeps the loop auditable, with the LLM confined to scoring candidates (a deterministic fallback covers any candidates it omits) and writing rationale text, while retrieval, filtering, selection, sequencing, and routing remain deterministic;
(iii) fusion of the signals into one \texttt{ContextSnapshot} with per-signal ablation flags, allowing each signal's contribution to be isolated, while the six capabilities above are realised as constraints that the loop re-checks rather than prompt hints; and
(iv) a curated five-city catalogue with five travel modes, per-city fare tables, wheelchair, sensory-friendly and pace toggles, and OSRM-routed polylines cached on disk for offline reproducibility.
The system is open-source and available at \url{https://github.com/kwanhui/public-adaptiveTourAgent-CIKM2026}, and a short demonstration video is available at \url{https://youtu.be/qWlkl9_vnp8}.

\section{Related Work}
\label{sec:related-work}

\subsection{Tour Recommendation}
\label{ssec:rw-tour}

Tour recommendation has been studied for over a decade, with the dominant formulation casting an itinerary as an instance of the Orienteering Problem~\cite{Vansteenwegen2011EJOR}, where a planner selects a subset of POIs to maximise interest under time and travel-distance constraints.
Surveys of mobile and personalised tourism systems~\cite{Gavalas2014JNCA, Halder2024AppliedSoftComputing} show that most deployed solutions assume a static input context: the tourist's profile, the POI graph, and the visit budget are fixed before the trip begins.
Our prior work follows this lineage, with PersTour~\cite{Lim2018KAIS} optimising personalised itineraries using visit-duration estimates and later extensions incorporating queuing time~\cite{Halder2022DMKD}, group-level crowd dynamics~\cite{Liu2025JBD}, and learned dynamic POI generation~\cite{Halder2025TRS}.
A second line of work uses LLMs to generate itineraries directly from natural-language requests.
LLM-Mob~\cite{Wang2023LLMMob}, \citet{Li2024SIGIR}, LLMMove~\cite{Feng2024CAI}, and the retrieval-augmented RALLM-POI~\cite{Li2025PRICAI} apply LLMs to next-POI prediction, while ItiNera~\cite{Tang2024EMNLP} couples an LLM with a spatial optimiser to assemble multi-stop walking itineraries.
TravelPlanner~\cite{Xie2024ICML} provides the first large benchmark for tool-using language agents for travel planning and reports that even GPT-4 succeeds on under 1\% of queries.
Across these works, the LLM is primarily used as a one-shot generator: an itinerary is generated for a request, but no mechanism feeds mid-trip events back into the planning process.

\subsection{Adaptive Tour Recommendation with Agentic LLMs}
\label{ssec:rw-adaptive-llm}

The intersection of adaptive tour recommendation and agentic LLMs remains relatively unexplored.
General agent frameworks such as ReAct~\cite{Yao2023ICLR} and Reflexion~\cite{Shinn2023NeurIPS} establish the building blocks for interleaved reasoning and tool use, together with verbal self-reflection on outcomes, allowing an LLM to update its plan as new observations arrive.
\citet{Gundawar2024Modulo} apply the LLM-Modulo pattern to travel planning by pairing an LLM proposer with external verifiers, reporting a 4.6$\times$ improvement for GPT-4-Turbo on TravelPlanner; however, their loop operates only during plan construction and does not consume real-world signals from a trip in progress.
\citet{Choi2025arXivATLAS} push this further with a constraints-aware multi-agent framework whose planner-checker loop, interleaved search, and multi-turn feedback increase the TravelPlanner final pass rate from 23.3\% to 44.4\%.
Their adaptivity remains within plan construction and stops once a plan is accepted; in contrast, ours operates during execution, locking completed stops and re-optimising only the remaining tail for as long as the trip continues.
Recent travel-planning systems~\cite{Karmakar2025TripTide, Chen2024TravelAgent, Ning2025DeepTravel, Chaudhuri2025TripCraft, Singh2024EMNLPIndustry, Mayr2025RecSoGood, Banerjee2025ITT, Choi2025arXivATLAS} have advanced initial-plan quality but stop short of maintaining a persistent mid-trip controller over weather, crowd, transit, and user-state signals.
Our system addresses this gap with a closed feedback loop operating over a context snapshot fused from multiple data sources.

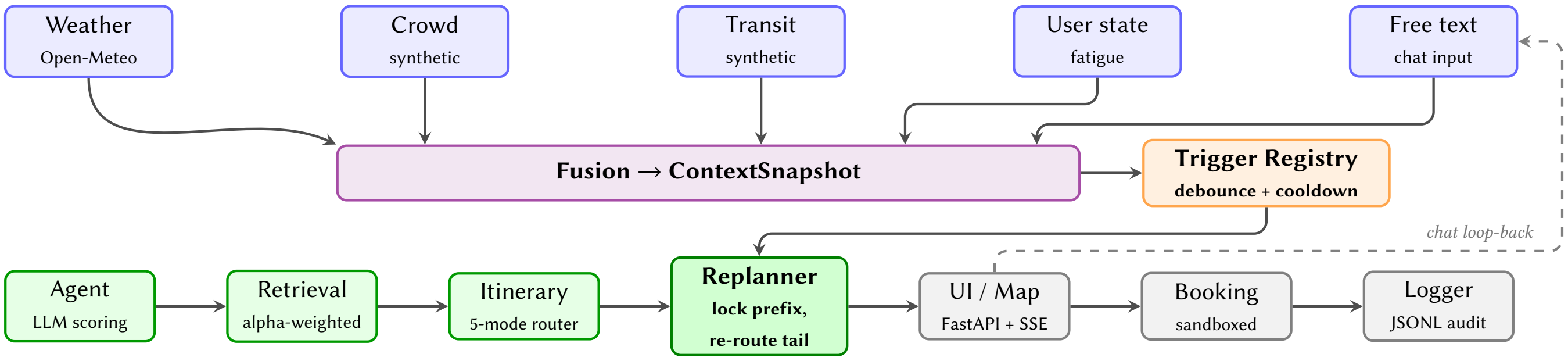
\begin{figure*}[t]
  \centering
  \begin{tikzpicture}[
  font=\small\sffamily,
  every node/.style={align=center, inner sep=3pt},
  module/.style={
    rectangle, rounded corners=3pt,
    draw=black!60, thick,
    minimum width=1.7cm, minimum height=0.62cm,
    fill=white,
  },
  signal/.style={
    module, fill=blue!8, draw=blue!60, minimum width=1.9cm,
  },
  fuse/.style={
    module, fill=violet!10, draw=violet!70, font=\small\sffamily\bfseries,
    minimum width=8.45cm,
  },
  trig/.style={
    module, fill=orange!12, draw=orange!70, font=\small\sffamily\bfseries,
    minimum width=2.8cm,
  },
  plan/.style={
    module, fill=green!10, draw=green!60!black,
  },
  rep/.style={
    plan, fill=green!18, draw=green!50!black,
    font=\small\sffamily\bfseries, minimum width=2.0cm,
  },
  ui/.style={
    module, fill=gray!10, draw=black!50,
  },
  arr/.style={->, >=stealth, thick, black!70},
  arrdash/.style={->, >=stealth, thick, dashed, black!50},
  bus/.style={arr, rounded corners=4pt},
  busdash/.style={arrdash, rounded corners=4pt},
  node distance=0.8cm and 0.8cm,
]

\node[signal] (sw)                    {Weather\\\scriptsize Open-Meteo};
\node[signal, right=1.9cm of sw] (sc) {Crowd\\\scriptsize synthetic};
\node[signal, right=1.9cm of sc] (st) {Transit\\\scriptsize synthetic};
\node[signal, right=1.9cm of st] (su) {User state\\\scriptsize fatigue};
\node[signal, right=1.9cm of su] (sf) {Free text\\\scriptsize chat input};

\node[fuse, below=0.76cm of st, xshift=-0.6cm] (fuse) {Fusion $\rightarrow$ ContextSnapshot};
\node[trig, right=0.7cm of fuse] (trig) {Trigger Registry\\\scriptsize debounce + cooldown};

\node[plan, below=0.78cm of fuse.south west, anchor=north west, xshift=-3.78cm] (agent) {Agent\\\scriptsize LLM scoring};
\node[plan, right=of agent] (retr)  {Retrieval\\\scriptsize alpha-weighted};
\node[plan, right=of retr]  (itin)  {Itinerary\\\scriptsize 5-mode router};
\node[rep,  right=of itin]  (rep)   {Replanner\\\scriptsize lock prefix,\\\scriptsize re-route tail};
\node[ui,   right=of rep]   (uiblk) {UI / Map\\\scriptsize FastAPI + SSE};
\node[ui,   right=of uiblk] (book)  {Booking\\\scriptsize sandboxed};
\node[ui,   right=of book]  (log)   {Logger\\\scriptsize JSONL audit};

\coordinate (chanhi) at ([yshift=-0.30cm]su.south);
\coordinate (chanlo) at ([yshift=-0.53cm]sf.south);
\coordinate (landu)  at ([xshift=-2.0cm]fuse.north east);
\coordinate (landf)  at ([xshift=-0.5cm]fuse.north east);

\draw[arr] (sw.south) to[out=-90, in=155] (fuse.north west);
\draw[arr] (sc.south) -- (fuse.north -| sc.south);
\draw[arr] (st.south) -- (fuse.north -| st.south);
\draw[bus] (su.south) -- (su.south |- chanhi) -- (landu |- chanhi) -- (landu);
\draw[bus] (sf.south) -- (sf.south |- chanlo) -- (landf |- chanlo) -- (landf);

\draw[arr] (fuse) -- (trig);

\coordinate (replane) at ([yshift=-0.3cm]trig.south);
\draw[bus] (trig.south) -- (trig.south |- replane) -- (rep.north |- replane) -- (rep.north);

\draw[arr] (agent) -- (retr);
\draw[arr] (retr)  -- (itin);
\draw[arr] (itin)  -- (rep);

\draw[arr] (rep)   -- (uiblk);
\draw[arr] (uiblk) -- (book);
\draw[arr] (book)  -- (log);

\coordinate (lblane) at ([yshift=0.24cm]uiblk.north);
\coordinate (lbcol)  at ([xshift=0.5cm]sf.east);
\draw[busdash] (uiblk.north) -- (uiblk.north |- lblane) -- (lbcol |- lblane)
  -- (lbcol |- sf.east) -- (sf.east);
\node[font=\scriptsize\itshape, black!55, anchor=south east]
  at ([xshift=-0.22cm, yshift=-0.01cm]lbcol |- lblane) {chat loop-back};

\end{tikzpicture}
  \vspace{-2mm}
  \caption{AdaptTour architecture. Five signal sources feed the fusion layer, which produces a \texttt{ContextSnapshot}. The trigger registry applies per-trigger debounce and cooldown, then the replanner pins the executed prefix and re-routes the tail by calling the agent / retrieval / itinerary pipeline. Outputs land in the UI, the sandboxed booking actuator, and the JSONL logger. The dashed loop-back arrow shows that the UI's free-text chat input is itself a signal source, closing the adaptive loop.}
  \Description{A wide block diagram showing the architecture. The top row contains five signal sources (Weather, Crowd, Transit, User state, Free text) arrows down to a Fusion box that outputs a ContextSnapshot. The fusion box arrows right into a Trigger Registry box. The trigger registry drops down to a Replanner box. To the left of the Replanner is a horizontal pipeline of three boxes (Agent, Retrieval, Itinerary) arrows pointing into the Replanner. To the right of the Replanner is a horizontal output rail of three boxes (UI/Map, Booking, Logger). A dashed loop-back arrow goes from the UI box up to the Free text signal source.}
  \label{fig:architecture}
\end{figure*}

\section{System Description}
\label{sec:methodology}

We developed AdaptTour as a Python service with a single-page web UI (\autoref{fig:architecture}), further organised into nine core modules around two cross-cutting flows: a closed mid-trip replanning loop and a multi-signal context fusion pipeline.

\subsection{Signal Sources and Trigger Registry}

Mid-trip signals come from a pluggable set of sources: a recorded JSONL replayer for the demonstration scenarios, an Open-Meteo weather adapter that requires no API key, and synthesised crowd and transit sources.
Only weather is real; crowd, transit, and fatigue are simulated for demo purposes, but can be modified to connect to real external sources.
The trigger registry fires seven typed triggers (rain onset above 1mm/h, storm, crowd spike, venue closure, transit disruption, fatigue, free-text request; a storm suppresses rain onset) under per-trigger debounce (60s for rain) and cooldown (10min), both clocked on scenario time so the demo can advance the day while bounding how often a flickering signal re-fires.

\subsection{Multi-Signal Context Fusion}

The \texttt{fusion} module merges source batches into one snapshot carrying the latest weather, crowd, transit, and user-state readings, together with itinerary position, executed-prefix metadata, and running cost and CO\textsubscript{2}e totals.
The three simulated signals are deterministic generators, not learned models, and we next elaborate their construction.
Crowd intensity is POI popularity times the larger of two hour-of-day Gaussian peaks centred at 12:00 and 16:00, thresholded at 0.25 and 0.55 into low, medium, and high, with queue estimates of 5, 15, 35, and 60 minutes as intensity rises through 0.85.
Transit returns the routing-table baseline duration for an edge and never synthesises a disruption; disruptions come from a recorded trace, one of which inflates a Singapore leg to 65 minutes at 13:00 and restores it to 30 at 15:30, or from a transit keyword in a user note.
Fatigue accumulates at 0.06 per hour plus 0.04 per visit, scaled by $1+0.05(n-1)$ for a party of $n$, reduced by 0.15 after a break within 30 minutes, and increased by 0.35 by an ``I'm tired'' note, with \texttt{fatigue\_high} firing at 0.85.
Each signal sits behind a typed reading, so a live feed can replace it without modifying the fusion module or replanner.
A \texttt{disable=} flag zeroes specific signals before the snapshot reaches the replanner, providing a single ablation surface for per-signal isolation studies.
Each \texttt{TriggerEvent} carries its kind, severity, affects, and snapshot id, so the JSONL log alone can reconstruct any decision.

\subsection{Agentic Replanning Loop}

The loop is a closed-loop controller: typed triggers pass through a debounced registry into prefix-locked re-optimisation of the tail, with every constraint re-enforced on each pass rather than only at plan time.
The driver in \texttt{replanner.loop} ticks once per signal observation, builds a snapshot, and runs the registry; when a trigger fires, the replanner executes two stages.

\textbf{Stage 1: constrained tail re-scoring.}
The replanner locks the executed prefix (completed visits cannot be revoked) and re-decides only the remaining.
Every trigger fired on the tick is handled in a single replan rather than separately, and triggers compose by type rather than through an explicit priority order.
Hard constraints intersect: closed venues, hand-removed stops, and member-vetoed categories are unioned into a single exclusion set, while rain or storm adds \texttt{require\_indoor=True}.
Soft signals combine into one score vector, applying a $0.5$ penalty to crowded candidates and a $1.25$ lift to a boosted member's category, while a free-text note is parsed for weather, transit, and fatigue keywords and also carried verbatim into the scoring prompt so the model can act on intent missed by the parser.
One joint re-optimisation then resolves the combined signals, so a hard constraint always takes precedence over a soft preference, while a burst of simultaneous signals costs one pair of LLM calls rather than one pair per trigger; the registry's cooldowns further bound how often the loop can re-fire.
The candidate set is passed to a single LLM scoring call at $T=0.0$ for repeatable rankings, returning per-POI scores as JSON read through a fence-tolerant parser.
Any POI omitted by the model falls back to a deterministic blend of popularity and category alignment, so the optimiser never receives an empty slot.

\textbf{Stage 2: rationale generation.}
A second call at $T=0.3$ generates a rationale under sixty words explaining the visible change, which is logged both to the chat panel and to the JSONL audit trail.

Across the loop, the model does two things: per-POI scoring and rationale generation; retrieval, filtering, selection and sequencing under the time and money caps, mode choice, debounce, prefix locking, and diffing remain deterministic, similar to our guardrailed LLM tutor~\cite{Lim2026CIKMSAGE}.
The agent module wraps a provider-agnostic client (default \texttt{gpt-4o-mini}) with usage tracking, per-session cost caps, and structured-output parsing, so a provider can be substituted without modifying the replanner.

\subsection{Retrieval, Routing, and Geometry}

The \texttt{retrieval} module first applies structured filters (kid-friendly, indoor, open-at-hour, wheelchair, dietary, low-stimulation), then ranks the surviving POIs by $\alpha$-weighted category alignment blended with normalised popularity ($\alpha{=}0.7$).
Only the top $k$ reach the scoring prompt, with $k{=}12$ at every call site, so the candidate list ranked by the model is bounded independently of catalogue size; the deterministic pass ahead of it performs a single filtering sweep over the catalogue followed by a sort of the survivors.
Prompt width is not yet bounded end to end: the context note sent with the candidates still lists every crowded or closed POI in the snapshot, and scoping it to the upcoming and candidate POIs is a known local change required before city-scale deployment.

The catalogue currently includes five cities (Singapore, Melbourne, London, New York, Paris), each with 15 POIs and 5 to 10 accommodations under a uniform schema (open hours, category, popularity, party-multiplied fee, access flags).
Travel is routed across five modes (walk, bike-share, transit, ride-hailing, drive) with per-city fare tables and brand labels (Singapore MRT, London Tube, Paris m\'etro); \texttt{pick\_mode} selects based on distance, party size, remaining money, and the low-carbon and wheelchair flags, applying per-mode circuity factors and wait times.
Map polylines are road-snapped OSRM routes for each leg, cached on disk and committed so that the visualisation reproduces offline.

\subsection{Beyond the Replanning Loop}

Several constraints, outputs, and actuators sit alongside the loop; the individual features, which have appeared in isolation in prior systems, are not the key contribution, but their re-enforcement on every mid-trip revision rather only at initial plan generation.
\textbf{Money budget} caps cumulative entry-fee plus transit-fare spend (party-multiplied) within the greedy optimiser, alongside the time cap.
\textbf{Accessibility} is enforced where wheelchair, dietary, and low-stimulation flags pre-filter POIs during retrieval, while the wheelchair flag steers routing, addressing the critique of Mayr~et~al.~\cite{Mayr2025RecSoGood}.
\textbf{Per-visit reasoning} composes a \texttt{reasoning\_text} string and a numeric \texttt{reasoning\_scores} trace from values already computed by the optimiser (score gap to the runner-up, fatigue position, mode driver), using a template rather than an additional LLM call.
\textbf{Mid-trip group dynamics} gives each \texttt{GroupMember} vetoes that block a category outright and boosts that lift it; unlike plan-time aggregation~\cite{Liu2025JBD}, a veto cast mid-trip from the UI re-routes the tail and persists across subsequent replans.
\textbf{Sandboxed booking} writes POI-ticket and accommodation bookings to an audit trail with synthetic confirmation codes and no external calls for now.
\textbf{Per-leg CO\textsubscript{2}e} is recorded per visit using factors from Banerjee~et~al.~\cite{Banerjee2025ITT} and IPCC AR6, with a low-carbon flag downweighting high-emission options in the optimiser score.
A three-way pace selector tunes the fatigue coefficient (0.50/0.40/0.25) and per-stop buffer ($+$15/0/$-$5 min).

\subsection{User Interface}

The UI comprises a FastAPI server (\texttt{ui.server}) and a single static page.
The form carries city, start/end datetimes (single- or multi-day automatically), a profile preset (Solo, Couple, Friends, Family), the low-carbon, wheelchair, and sensory-friendly toggles, the pace selector, and, for Friends and Family, a per-member veto and boost panel.
Trigger buttons and a free-text chat box feed the same fusion pipeline as weather and crowd.
A sticky metrics card shows session LLM cost, tour spend, CO\textsubscript{2}e, and replan count.
Visit cards carry the time window, name, category, fee, \texttt{reasoning\_text} under ``Why this stop'', the score trace and alternatives behind icons, \emph{Book} and \emph{remove} controls, and an \emph{Undo}.
Transport-leg cards render the chosen mode (city-aware label), routed distance, time, fare, and CO\textsubscript{2}e, matching the Leaflet polyline colours.
Server-Sent Events push every replan, and the map redraws in place; when hard filters prune the catalogue, the UI reports how many stops remain and may suggest relaxing one if required.

\section{Demonstration Scenarios}
\label{sec:experiments}

\begin{figure}[t]
  \centering
  \includegraphics[width=\columnwidth]{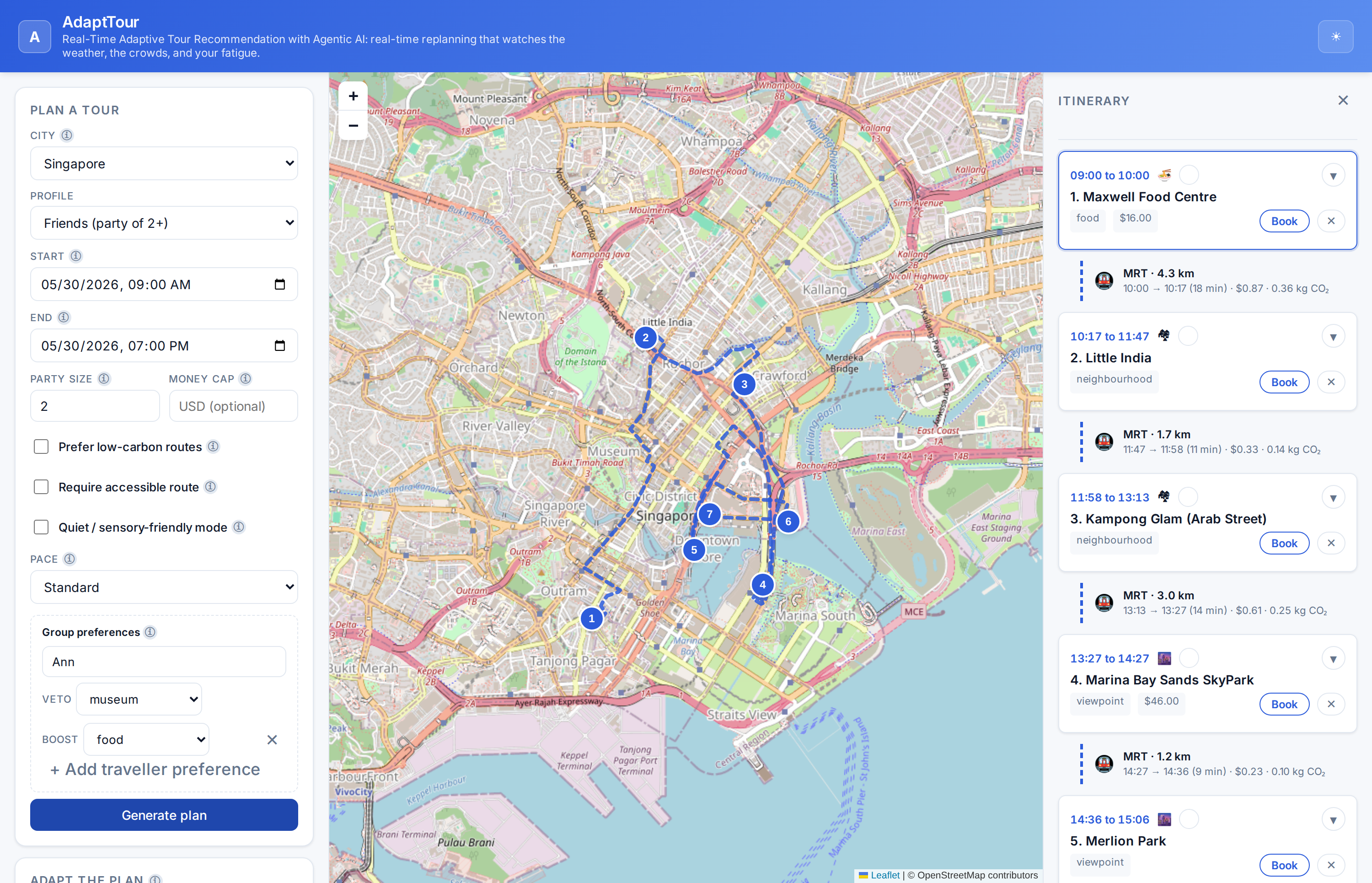}
  \caption{Live demo for a Friends-of-two group in Singapore with a per-member veto (no museums) and boost (food). The right rail lists each stop with its window and fee, per-leg transport cards (mode, routed distance, fare, CO\textsubscript{2}e), and \emph{Book} and remove controls.}
  \Description{A screenshot of the AdaptTour web interface. A header reads ``AdaptTour'' above the tagline ``Real-Time Adaptive Tour Recommendation with Agentic AI: real-time replanning that watches the weather, the crowds, and your fatigue''. The left sidebar shows the tour form (city Singapore, Friends profile, party of two) with a group-preferences panel where a traveller (Ann) vetoes the museum category and boosts food. The centre shows a Singapore map with a seven-marker route polyline. The right rail lists the visits in order (Maxwell Food Centre, Little India, Kampong Glam (Arab Street), Marina Bay Sands SkyPark, Merlion Park, and further stops below the fold), each with a time window, fee, a Book button and a remove cross, with transport-leg cards showing the chosen mode (MRT on every leg shown), routed distance, fare, and CO2e between stops.}
  \label{fig:ui}
\end{figure}

We describe four scenarios; three are provided as JSONL replays under \texttt{demo/\allowbreak sample-inputs/\allowbreak scenarios/}, and every run logs \texttt{snapshot}, \texttt{trigger}, and \texttt{replan} events, allowing any decision to be replayed.
Deterministic components (catalogue, fares, routing) reproduce exactly; POI choices depend on the live model, so the runs below are representative.
In our demo, attendees can select a city and profile, generate a tour, and then fire triggers or type a request to watch the plan re-form.

\textbf{Use Case 1: Mid-trip replanning under rain.}
A family-of-four Singapore tour starts at 09:00; the recorded weather trace turns to rain (4.5mm/h, peaking at 6mm/h) at 11:30, when two outdoor stops are scheduled.
After a 60-second debounce, the \texttt{weather\_\allowbreak rain\_\allowbreak onset} trigger fires; the replanner locks the morning prefix, the fused rain condition sets \texttt{require\_\allowbreak indoor}, and rescoring swaps the Gardens by the Bay segment for the ArtScience and National museums.
The chat panel logs the diff (``2 dropped, 2 inserted'') and a rationale, while total LLM cost stays under \$0.05 with \texttt{gpt-4o-mini}.

\textbf{Use Case 2: Multi-day tour with accommodation matching.}
A family of two requests a Singapore trip from 2026-06-01 to 2026-06-03.
The \texttt{find-accommodation} endpoint filters the catalogue to two candidates that pass the kid-friendly and near-MRT filters under a \$300/night cap and scores them with the LLM; the selected hotel anchors three daily itineraries, with POIs pinned across days so no entry repeats.
One model-dependent run returns three days and fourteen visits at \$497.82 in fees and fares, with 3.21kg of CO\textsubscript{2}e.

\textbf{Use Case 3: Sustainability comparison via low-carbon flag.}
For a family-of-two day plan with a money budget loose enough to admit ride-hailing, toggling the \texttt{prefer\_low\_carbon} flag switches medium-distance hops from ride-hailing to walking, cycling, and transit.
With the visited POIs held fixed, toggling the flag in one such run reduces trip CO\textsubscript{2}e from 6.07kg to 1.38kg, a 4.4$\times$ reduction, and the per-visit cards show the chosen mode for each leg so that each routing decision is visible rather than buried in an aggregate.

\textbf{Use Case 4: Free-text mid-trip refinement.}
A typed chat message, ``the kids want dinner now, skip the next museum'', pushes a \texttt{user\_request} trigger through the same fusion pipeline as weather and crowd, and the note is fed verbatim into the scoring prompt. 
The UI first echoes a short interpretation
(``Understood: working a food stop into the plan nearby'') so the traveller sees how the request was interpreted rather than receiving no feedback, covering intents that the keyword parser does not map to a typed signal (heat, hunger, cost, drop-this).
In a sample run, the replanner drops the upcoming museum, inserts a nearby food stop, and updates the rationale.
This addresses the mid-trip refinement gap left open by Singh~et~al.~\cite{Singh2024EMNLPIndustry}, whose conversational handling operates only at plan time.

\textbf{Reproducibility.}
Switching the city dropdown re-runs the same plan against any of the five catalogues (Singapore $\to$ Paris switches MRT to m\'etro at \$0.10 $\to$ \$0.65 per km).
Sweeping pace over an 09:00 to 17:00 window returns 3, 4, and 4 stops for a family-of-two profile (405/390/370 minutes of in-POI time), while \texttt{require\_wheelchair} drops inaccessible POIs and excludes cycle from \texttt{pick\_mode}.
The four core contracts (retrieval, optimisation, routing, and the replanning loop) are covered by the repository's test suite, parametrised across the five cities; OSRM geometry is cached and committed, and \texttt{ATAU\_DISABLE\_OSRM=1} allows viewers to run offline.
A per-IP rate limiter and a per-session cost cap bound LLM spend, while a GitHub Action deploys the same container to a hosted Space.

\section{Conclusion and Future Work}
\label{sec:conclusion}

We presented AdaptTour, an agentic system that continues replanning after departure: typed triggers pass through a debounced registry, and a replanner locks the executed prefix and re-optimises the tail, with money budgets, accessibility, group vetoes, and carbon preference re-enforced on every revision.
The contribution is this control loop and integrated features rather than a single capability; the LLM scores candidates and writes rationales, while selection and sequencing remain deterministic.
Our evaluation is scenario-based for now, the crowd, transit, and fatigue signals are simulated, although it can be easily linked to the appropriate data providers.
The source codes, JSONL traces, and demonstration video are publicly available. 
The next step of this work is to extend to a quantitative study using the disruption scenarios of TripTide~\cite{Karmakar2025TripTide}, including measurement of latency.
Future directions include extensions with cross-day replanning, a mobile deployment, real-provider booking and connections to other real-life data sources.

\section*{GenAI Usage Disclosure}
\label{sec:genai-disclosure}

Generative AI assistance was used to help refine the writing and organisation of text that was originally drafted by the authors, as well as assist with the refactoring and documentation of source codes.
The authors reviewed and edited all such text and take full responsibility for the content of this paper.

\bibliographystyle{ACM-Reference-Format}
\balance
\bibliography{references/references}

\begin{thebibliography}{25}


\ifx \showCODEN    \undefined \def \showCODEN     #1{\unskip}     \fi
\ifx \showISBNx    \undefined \def \showISBNx     #1{\unskip}     \fi
\ifx \showISBNxiii \undefined \def \showISBNxiii  #1{\unskip}     \fi
\ifx \showISSN     \undefined \def \showISSN      #1{\unskip}     \fi
\ifx \showLCCN     \undefined \def \showLCCN      #1{\unskip}     \fi
\ifx \shownote     \undefined \def \shownote      #1{#1}          \fi
\ifx \showarticletitle \undefined \def \showarticletitle #1{#1}   \fi
\ifx \showURL      \undefined \def \showURL       {\relax}        \fi
\providecommand\bibfield[2]{#2}
\providecommand\bibinfo[2]{#2}
\providecommand\natexlab[1]{#1}
\providecommand\showeprint[2][]{arXiv:#2}
\makeatletter
\@ifundefined{NAT@parse@date}{}{\let\NAT@parse@date@orig\NAT@parse@date}
\@ifundefined{NAT@parse@date}{}{\def\NAT@parse@date#1#2#3#4#5#6@@{\NAT@parse@date@orig#1#2#3#4#5#6@@\def\NAT@tempyear{0000}\def\NAT@tempexlab{{?}}\ifx\NAT@year\NAT@tempyear\ifx\NAT@exlab\NAT@tempexlab\def\NAT@date{[n.\,d.]}\else\edef\NAT@date{[n.\,d.]\NAT@exlab}\fi\fi}}
\makeatother

\bibitem[Banerjee et~al\mbox{.}(2025)]%
        {Banerjee2025ITT}
\bibfield{author}{\bibinfo{person}{Ashmi Banerjee}, \bibinfo{person}{Tunar
  Mahmudov}, \bibinfo{person}{Emil Adler}, \bibinfo{person}{Fitri~Nur Aisyah},
  {and} \bibinfo{person}{Wolfgang W\"orndl}.} \bibinfo{year}{2025}\natexlab{}.
\newblock \showarticletitle{Modeling sustainable city trips: integrating
  {CO$_2$e} emissions, popularity, and seasonality into tourism recommender
  systems}.
\newblock \bibinfo{journal}{\emph{Information Technology \& Tourism}}
  \bibinfo{volume}{27}, \bibinfo{number}{1} (\bibinfo{year}{2025}),
  \bibinfo{pages}{189--226}.
\newblock


\bibitem[Chaudhuri et~al\mbox{.}(2025)]%
        {Chaudhuri2025TripCraft}
\bibfield{author}{\bibinfo{person}{Soumyabrata Chaudhuri},
  \bibinfo{person}{Pranav Purkar}, \bibinfo{person}{Ritwik Raghav},
  \bibinfo{person}{Shubhojit Mallick}, \bibinfo{person}{Manish Gupta},
  \bibinfo{person}{Abhik Jana}, {and} \bibinfo{person}{Shreya Ghosh}.}
  \bibinfo{year}{2025}\natexlab{}.
\newblock \showarticletitle{{TripCraft}: A Benchmark for Spatio-Temporally Fine
  Grained Travel Planning}. In \bibinfo{booktitle}{\emph{Proceedings of the
  63rd Annual Meeting of the Association for Computational Linguistics (Volume
  1: Long Papers) (ACL)}}. \bibinfo{pages}{17035--17064}.
\newblock


\bibitem[Chen et~al\mbox{.}(2024)]%
        {Chen2024TravelAgent}
\bibfield{author}{\bibinfo{person}{Aili Chen}, \bibinfo{person}{Xuyang Ge},
  \bibinfo{person}{Ziquan Fu}, \bibinfo{person}{Yanghua Xiao}, {and}
  \bibinfo{person}{Jiangjie Chen}.} \bibinfo{year}{2024}\natexlab{}.
\newblock \showarticletitle{{TravelAgent}: An {AI} Assistant for Personalized
  Travel Planning}.
\newblock \bibinfo{journal}{\emph{arXiv preprint arXiv:2409.08069}}
  (\bibinfo{year}{2024}).
\newblock


\bibitem[Choi et~al\mbox{.}(2025)]%
        {Choi2025arXivATLAS}
\bibfield{author}{\bibinfo{person}{Jihye Choi}, \bibinfo{person}{Jinsung Yoon},
  \bibinfo{person}{Jiefeng Chen}, \bibinfo{person}{Somesh Jha}, {and}
  \bibinfo{person}{Tomas Pfister}.} \bibinfo{year}{2025}\natexlab{}.
\newblock \bibinfo{title}{{ATLAS}: Constraints-Aware Multi-Agent Collaboration
  for Real-World Travel Planning}.
\newblock
\showeprint[arxiv]{2509.25586}


\bibitem[Feng et~al\mbox{.}(2024)]%
        {Feng2024CAI}
\bibfield{author}{\bibinfo{person}{Shanshan Feng}, \bibinfo{person}{Haoming
  Lyu}, \bibinfo{person}{Fan Li}, \bibinfo{person}{Zhu Sun}, {and}
  \bibinfo{person}{Caishun Chen}.} \bibinfo{year}{2024}\natexlab{}.
\newblock \showarticletitle{Where to Move Next: Zero-shot Generalization of
  {LLMs} for Next {POI} Recommendation}. In
  \bibinfo{booktitle}{\emph{Proceedings of the {IEEE} Conference on Artificial
  Intelligence (CAI)}}.
\newblock


\bibitem[Gavalas et~al\mbox{.}(2014)]%
        {Gavalas2014JNCA}
\bibfield{author}{\bibinfo{person}{Damianos Gavalas},
  \bibinfo{person}{Charalampos Konstantopoulos}, \bibinfo{person}{Konstantinos
  Mastakas}, {and} \bibinfo{person}{Grammati Pantziou}.}
  \bibinfo{year}{2014}\natexlab{}.
\newblock \showarticletitle{Mobile recommender systems in tourism}.
\newblock \bibinfo{journal}{\emph{Journal of Network and Computer
  Applications}}  \bibinfo{volume}{39} (\bibinfo{year}{2014}),
  \bibinfo{pages}{319--333}.
\newblock


\bibitem[Gundawar et~al\mbox{.}(2024)]%
        {Gundawar2024Modulo}
\bibfield{author}{\bibinfo{person}{Atharva Gundawar}, \bibinfo{person}{Mudit
  Verma}, \bibinfo{person}{Lin Guan}, \bibinfo{person}{Karthik Valmeekam},
  \bibinfo{person}{Siddhant Bhambri}, {and} \bibinfo{person}{Subbarao
  Kambhampati}.} \bibinfo{year}{2024}\natexlab{}.
\newblock \showarticletitle{Robust Planning with {LLM}-Modulo Framework: {Case}
  Study in Travel Planning}.
\newblock \bibinfo{journal}{\emph{arXiv preprint arXiv:2405.20625}}
  (\bibinfo{year}{2024}).
\newblock


\bibitem[Halder et~al\mbox{.}(2022)]%
        {Halder2022DMKD}
\bibfield{author}{\bibinfo{person}{Sajal Halder}, \bibinfo{person}{Kwan~Hui
  Lim}, \bibinfo{person}{Jeffrey Chan}, {and} \bibinfo{person}{Xiuzhen Zhang}.}
  \bibinfo{year}{2022}\natexlab{}.
\newblock \showarticletitle{{POI} recommendation with queuing time and user
  interest awareness}.
\newblock \bibinfo{journal}{\emph{Data Mining and Knowledge Discovery}}
  \bibinfo{volume}{36}, \bibinfo{number}{6} (\bibinfo{year}{2022}),
  \bibinfo{pages}{2379--2409}.
\newblock


\bibitem[Halder et~al\mbox{.}(2024)]%
        {Halder2024AppliedSoftComputing}
\bibfield{author}{\bibinfo{person}{Sajal Halder}, \bibinfo{person}{Kwan~Hui
  Lim}, \bibinfo{person}{Jeffrey Chan}, {and} \bibinfo{person}{Xiuzhen Zhang}.}
  \bibinfo{year}{2024}\natexlab{}.
\newblock \showarticletitle{A survey on personalized itinerary recommendation:
  From optimisation to deep learning}.
\newblock \bibinfo{journal}{\emph{Applied Soft Computing}}
  \bibinfo{volume}{152} (\bibinfo{year}{2024}), \bibinfo{pages}{111200}.
\newblock


\bibitem[Halder et~al\mbox{.}(2025)]%
        {Halder2025TRS}
\bibfield{author}{\bibinfo{person}{Sajal Halder}, \bibinfo{person}{Kwan~Hui
  Lim}, \bibinfo{person}{Jeffrey Chan}, {and} \bibinfo{person}{Xiuzhen Zhang}.}
  \bibinfo{year}{2025}\natexlab{}.
\newblock \showarticletitle{Deep Learning of Dynamic {POI} Generation and
  Optimisation for Itinerary Recommendation}.
\newblock \bibinfo{journal}{\emph{ACM Transactions on Recommender Systems}}
  \bibinfo{volume}{3}, \bibinfo{number}{4} (\bibinfo{year}{2025}),
  \bibinfo{pages}{51:1--51:29}.
\newblock


\bibitem[Karmakar et~al\mbox{.}(2025)]%
        {Karmakar2025TripTide}
\bibfield{author}{\bibinfo{person}{Priyanshu Karmakar},
  \bibinfo{person}{Soumyabrata Chaudhuri}, \bibinfo{person}{Shubhojit Mallick},
  \bibinfo{person}{Manish Gupta}, \bibinfo{person}{Abhik Jana}, {and}
  \bibinfo{person}{Shreya Ghosh}.} \bibinfo{year}{2025}\natexlab{}.
\newblock \showarticletitle{{TripTide}: A Benchmark for Adaptive Travel
  Planning under Disruptions}.
\newblock \bibinfo{journal}{\emph{arXiv preprint arXiv:2510.21329}}
  (\bibinfo{year}{2025}).
\newblock


\bibitem[Li and Lim(2025)]%
        {Li2025PRICAI}
\bibfield{author}{\bibinfo{person}{Kunrong Li} {and} \bibinfo{person}{Kwan~Hui
  Lim}.} \bibinfo{year}{2025}\natexlab{}.
\newblock \showarticletitle{{RALLM-POI}: Retrieval-Augmented LLM for Zero-Shot
  Next {POI} Recommendation with Geographical Reranking}. In
  \bibinfo{booktitle}{\emph{Proceedings of the Pacific Rim International
  Conference on Artificial Intelligence (PRICAI)}}. \bibinfo{pages}{210--218}.
\newblock


\bibitem[Li et~al\mbox{.}(2024)]%
        {Li2024SIGIR}
\bibfield{author}{\bibinfo{person}{Peibo Li}, \bibinfo{person}{Maarten de
  Rijke}, \bibinfo{person}{Hao Xue}, \bibinfo{person}{Shuang Ao},
  \bibinfo{person}{Yang Song}, {and} \bibinfo{person}{Flora~D. Salim}.}
  \bibinfo{year}{2024}\natexlab{}.
\newblock \showarticletitle{Large Language Models for Next Point-of-Interest
  Recommendation}. In \bibinfo{booktitle}{\emph{Proceedings of the 47th
  International ACM SIGIR Conference on Research and Development in Information
  Retrieval (SIGIR)}}. \bibinfo{pages}{1463--1472}.
\newblock


\bibitem[Lim et~al\mbox{.}(2018)]%
        {Lim2018KAIS}
\bibfield{author}{\bibinfo{person}{Kwan~Hui Lim}, \bibinfo{person}{Jeffrey
  Chan}, \bibinfo{person}{Christopher Leckie}, {and} \bibinfo{person}{Shanika
  Karunasekera}.} \bibinfo{year}{2018}\natexlab{}.
\newblock \showarticletitle{Personalized trip recommendation for tourists based
  on user interests, points of interest visit durations and visit recency}.
\newblock \bibinfo{journal}{\emph{Knowledge and Information Systems}}
  \bibinfo{volume}{54}, \bibinfo{number}{2} (\bibinfo{year}{2018}),
  \bibinfo{pages}{375--406}.
\newblock


\bibitem[Lim et~al\mbox{.}(2026)]%
        {Lim2026CIKMSAGE}
\bibfield{author}{\bibinfo{person}{Kwan~Hui Lim}, \bibinfo{person}{Jing Ren},
  \bibinfo{person}{Yimiao Zhang}, \bibinfo{person}{Stefanie Chye}, {and}
  \bibinfo{person}{Amy Wong}.} \bibinfo{year}{2026}\natexlab{}.
\newblock \showarticletitle{{SAGE}: A Guardrailed {LLM} Tutoring System with
  Scaffolded Self-Regulated Learning for Adult Education}. In
  \bibinfo{booktitle}{\emph{Proceedings of the 35th ACM International
  Conference on Information and Knowledge Management (CIKM '26)}}.
  \bibinfo{publisher}{ACM}, \bibinfo{address}{New York, NY, USA}.
\newblock
\href{https://doi.org/10.1145/3799682.3840260}{doi:\nolinkurl{10.1145/3799682.3840260}}


\bibitem[Liu et~al\mbox{.}(2025)]%
        {Liu2025JBD}
\bibfield{author}{\bibinfo{person}{Junhua Liu}, \bibinfo{person}{Aldy Gunawan},
  \bibinfo{person}{Kristin~L. Wood}, {and} \bibinfo{person}{Kwan~Hui Lim}.}
  \bibinfo{year}{2025}\natexlab{}.
\newblock \showarticletitle{Optimizing group utility in itinerary planning: a
  strategic and crowd-aware approach}.
\newblock \bibinfo{journal}{\emph{Journal of Big Data}} \bibinfo{volume}{12},
  \bibinfo{number}{1} (\bibinfo{year}{2025}), \bibinfo{pages}{201}.
\newblock


\bibitem[Mayr et~al\mbox{.}(2025)]%
        {Mayr2025RecSoGood}
\bibfield{author}{\bibinfo{person}{Gregor Mayr}, \bibinfo{person}{Markus
  Reiter-Haas}, {and} \bibinfo{person}{Elisabeth Lex}.}
  \bibinfo{year}{2025}\natexlab{}.
\newblock \showarticletitle{Mind the Gap: Urban-Rural Disparities in Wheelchair
  Accessibility for {POI} Recommendations}. In
  \bibinfo{booktitle}{\emph{Recommender Systems for Sustainability and Social
  Good (RecSoGood) Workshop, in conjunction with ACM RecSys}}.
  \bibinfo{pages}{108--116}.
\newblock


\bibitem[Ning et~al\mbox{.}(2025)]%
        {Ning2025DeepTravel}
\bibfield{author}{\bibinfo{person}{Yansong Ning}, \bibinfo{person}{Rui Liu},
  \bibinfo{person}{Jun Wang}, \bibinfo{person}{Kai Chen}, \bibinfo{person}{Wei
  Li}, \bibinfo{person}{Jun Fang}, \bibinfo{person}{Kan Zheng},
  \bibinfo{person}{Naiqiang Tan}, {and} \bibinfo{person}{Hao Liu}.}
  \bibinfo{year}{2025}\natexlab{}.
\newblock \showarticletitle{{DeepTravel}: An End-to-End Agentic Reinforcement
  Learning Framework for Autonomous Travel Planning Agents}.
\newblock \bibinfo{journal}{\emph{arXiv preprint arXiv:2509.21842}}
  (\bibinfo{year}{2025}).
\newblock


\bibitem[Shinn et~al\mbox{.}(2023)]%
        {Shinn2023NeurIPS}
\bibfield{author}{\bibinfo{person}{Noah Shinn}, \bibinfo{person}{Federico
  Cassano}, \bibinfo{person}{Edward Berman}, \bibinfo{person}{Ashwin Gopinath},
  \bibinfo{person}{Karthik Narasimhan}, {and} \bibinfo{person}{Shunyu Yao}.}
  \bibinfo{year}{2023}\natexlab{}.
\newblock \showarticletitle{{Reflexion}: Language Agents with Verbal
  Reinforcement Learning}. In \bibinfo{booktitle}{\emph{Advances in Neural
  Information Processing Systems (NeurIPS)}}.
\newblock


\bibitem[Singh et~al\mbox{.}(2024)]%
        {Singh2024EMNLPIndustry}
\bibfield{author}{\bibinfo{person}{Harmanpreet Singh}, \bibinfo{person}{Nikhil
  Verma}, \bibinfo{person}{Yixiao Wang}, \bibinfo{person}{Manasa Bharadwaj},
  \bibinfo{person}{Homa Fashandi}, \bibinfo{person}{Kevin Ferreira}, {and}
  \bibinfo{person}{Chul Lee}.} \bibinfo{year}{2024}\natexlab{}.
\newblock \showarticletitle{Personal Large Language Model Agents: A Case Study
  on Tailored Travel Planning}. In \bibinfo{booktitle}{\emph{Proceedings of the
  2024 Conference on Empirical Methods in Natural Language Processing: Industry
  Track (EMNLP Industry)}}. \bibinfo{pages}{486--514}.
\newblock


\bibitem[Tang et~al\mbox{.}(2024)]%
        {Tang2024EMNLP}
\bibfield{author}{\bibinfo{person}{Yihong Tang}, \bibinfo{person}{Zhaokai
  Wang}, \bibinfo{person}{Ao Qu}, \bibinfo{person}{Yihao Yan},
  \bibinfo{person}{Zhaofeng Wu}, \bibinfo{person}{Dingyi Zhuang},
  \bibinfo{person}{Jushi Kai}, \bibinfo{person}{Kebing Hou},
  \bibinfo{person}{Xiaotong Guo}, \bibinfo{person}{Jinhua Zhao},
  \bibinfo{person}{Zhan Zhao}, {and} \bibinfo{person}{Wei Ma}.}
  \bibinfo{year}{2024}\natexlab{}.
\newblock \showarticletitle{{ItiNera}: Integrating Spatial Optimization with
  Large Language Models for Open-domain Urban Itinerary Planning}. In
  \bibinfo{booktitle}{\emph{Proceedings of the 2024 Conference on Empirical
  Methods in Natural Language Processing: Industry Track (EMNLP Industry)}}.
  \bibinfo{pages}{1413--1432}.
\newblock


\bibitem[Vansteenwegen et~al\mbox{.}(2011)]%
        {Vansteenwegen2011EJOR}
\bibfield{author}{\bibinfo{person}{Pieter Vansteenwegen},
  \bibinfo{person}{Wouter Souffriau}, {and} \bibinfo{person}{Dirk
  Van~Oudheusden}.} \bibinfo{year}{2011}\natexlab{}.
\newblock \showarticletitle{The Orienteering Problem: A Survey}.
\newblock \bibinfo{journal}{\emph{European Journal of Operational Research}}
  \bibinfo{volume}{209}, \bibinfo{number}{1} (\bibinfo{year}{2011}),
  \bibinfo{pages}{1--10}.
\newblock


\bibitem[Wang et~al\mbox{.}(2023)]%
        {Wang2023LLMMob}
\bibfield{author}{\bibinfo{person}{Xinglei Wang}, \bibinfo{person}{Meng Fang},
  \bibinfo{person}{Zichao Zeng}, {and} \bibinfo{person}{Tao Cheng}.}
  \bibinfo{year}{2023}\natexlab{}.
\newblock \showarticletitle{Where Would {I} Go Next? {Large} Language Models as
  Human Mobility Predictors}.
\newblock \bibinfo{journal}{\emph{arXiv preprint arXiv:2308.15197}}
  (\bibinfo{year}{2023}).
\newblock


\bibitem[Xie et~al\mbox{.}(2024)]%
        {Xie2024ICML}
\bibfield{author}{\bibinfo{person}{Jian Xie}, \bibinfo{person}{Kai Zhang},
  \bibinfo{person}{Jiangjie Chen}, \bibinfo{person}{Tinghui Zhu},
  \bibinfo{person}{Renze Lou}, \bibinfo{person}{Yuandong Tian},
  \bibinfo{person}{Yanghua Xiao}, {and} \bibinfo{person}{Yu Su}.}
  \bibinfo{year}{2024}\natexlab{}.
\newblock \showarticletitle{{TravelPlanner}: A Benchmark for Real-World
  Planning with Language Agents}. In \bibinfo{booktitle}{\emph{Proceedings of
  the 41st International Conference on Machine Learning (ICML)}}.
\newblock


\bibitem[Yao et~al\mbox{.}(2023)]%
        {Yao2023ICLR}
\bibfield{author}{\bibinfo{person}{Shunyu Yao}, \bibinfo{person}{Jeffrey Zhao},
  \bibinfo{person}{Dian Yu}, \bibinfo{person}{Nan Du}, \bibinfo{person}{Izhak
  Shafran}, \bibinfo{person}{Karthik Narasimhan}, {and} \bibinfo{person}{Yuan
  Cao}.} \bibinfo{year}{2023}\natexlab{}.
\newblock \showarticletitle{{ReAct}: Synergizing Reasoning and Acting in
  Language Models}. In \bibinfo{booktitle}{\emph{Proceedings of the
  International Conference on Learning Representations (ICLR)}}.
\newblock


\end{thebibliography}

\end{document}